%% file: main.tex
\documentclass[10pt]{article} % For LaTeX2e

\usepackage[preprint]{tmlr}

\input{math_commands.tex}

\usepackage{hyperref}
\usepackage{url}
\usepackage{placeins}
\usepackage{graphicx}
\usepackage{booktabs}
\usepackage{multirow}
\usepackage{amsmath}
\usepackage{amssymb}
\graphicspath{{figs_new/}}

\title{When Models Fail Together: Measuring Cross-Model Failure Universality in Image Classification}

\author{\name Sarthak Chauhan \email sarthak4156@gmail.com \\
      \addr Independent Researcher \\
      Greater Noida, India}

\def\month{MM}  % Insert correct month for camera-ready version
\def\year{YYYY} % Insert correct year for camera-ready version
\def\openreview{\url{https://openreview.net/forum?id=XXXX}} % Insert correct link to OpenReview for camera-ready version

\begin{document}

\maketitle

\begin{abstract}
Image classifiers with similar accuracy can make the same mistakes or different ones, and an accuracy table cannot tell which. We study \emph{failure universality}: the fraction of images that every model in a suite misclassifies. Across twelve ImageNet classifiers, $6.91\%$ of validation images (3{,}456) are misclassified by all twelve. Even after conditioning on each class's difficulty, this is about $270\times$ more than independence predicts (the enrichment grows with suite size, from $2.4\times$ for pairs), and the excess persists across 45 ImageNet-C conditions on a matched seven-model suite. The tail is not recovered by ensembling (1 of 3{,}456 at top-1), and a blind two-annotator audit with a control sample finds label-space ambiguity in $56.7\%$ of universal failures versus $34.0\%$ of ordinary errors.
\end{abstract}

\section{Introduction}
\label{sec:intro}

Two classifiers with the same top-1 accuracy may fail on almost the same images or on almost disjoint ones. In the first case, swapping architectures or ensembling buys little and the residual error says something about the data; in the second, diversity should recover much of the error. Accuracy, calibration, and mean corruption error are computed one model at a time and cannot distinguish the two.

Prior work shows that ImageNet errors are strongly correlated across models. Pairwise error consistency \citep{geirhos2020beyond} quantifies agreement between two models; \citet{meding2022trivial} identify examples that are trivial or impossible across models; \citet{idrissi2022imagenetx} and \citet{peychev2023automated} annotate remaining errors by factors of variation or error type; and \citet{vasudevan2022dough} review them manually. We contribute a complementary, suite-level measurement. We define the \emph{universal-failure rate} $U$, the fraction of images misclassified by every model in a suite, together with the full wrongness distribution, and ask four questions. (i) How much of the overlap is explained by class difficulty? (ii) How does it behave under corruption? (iii) What does the tail contain, and can ensembling recover it? (iv) Can pairwise statistics stand in for $U$?

Our findings are as follows.
\begin{itemize}
\item \textbf{Shared failure beyond class difficulty.} $6.91\%$ of ImageNet validation images are universal failures for twelve models. A naive null yields an enrichment of order $10^7$, but this mainly reflects how weak that null is. A class-conditional null and a class-stratified permutation null give about $270\times$; this enrichment grows with suite size (Section~\ref{sec:nullresults}, Appendix~\ref{app:modelcount}).
\item \textbf{Persistence under corruption.} Enrichment stays above one in all 45 ImageNet-C conditions on a matched seven-model suite and is largest for mild corruptions. At the class level, the overlap among each model's hardest classes is above the null at mild severity and close to the null level at high severity (Sections~\ref{sec:corruption}--\ref{sec:dissociation}).
\item \textbf{The tail resists ensembling and is partly ambiguous.} Ensembling recovers essentially none of it, and the true class is ranked lower than for the ensemble's other errors. A blind, controlled audit shows universal failures involve label-space ambiguity more often than ordinary errors ($56.7\%$ vs.\ $34.0\%$), though $43\%$ are hard-but-valid (Section~\ref{sec:tail}).
\item \textbf{Pairwise agreement is informative but not a substitute.} Mean pairwise $\kappa$ predicts $U$ across subsets even after controlling for suite size and the best single-model error rate; $U$ adds a directly interpretable suite-level count with its own null (Section~\ref{sec:kappa}).
\end{itemize}

\section{Related Work}
\label{sec:related}

\paragraph{Robustness under distribution shift.} Benchmarks such as ImageNet-C \citep{hendrycks2019benchmarking}, ImageNet-A \citep{hendrycks2021natural}, ImageNet-R \citep{hendrycks2021many} and ImageNet-V2 \citep{recht2019imagenet} show that robustness depends on the type of shift, architecture and training recipe \citep{hendrycks2021many, liu2024comprehensive, tang2022robustart, taori2020measuring}. They summarize each model on its own, so they do not say whether models fail on the same images.

\paragraph{Calibration and selective prediction.} Calibration \citep{guo2017calibration} and selective prediction \citep{geifman2017selective, galil2023whatcanwelearn, cattelan2024fix} ask whether a model's confidence tracks its own correctness. We ask whether images that are hard for one model are hard for others.

\paragraph{Correlated errors and model similarity.} \citet{geirhos2020beyond} define pairwise error consistency via Cohen's $\kappa$. \citet{meding2022trivial} show that a substantial part of ImageNet is trivial or impossible across models. \citet{idrissi2022imagenetx} find consistent failure patterns across many models at the level of annotated factors, and \citet{peychev2023automated} build a taxonomy of the remaining errors of strong models. \citet{meding2022trivial} also examine the suite-wide intersection of all-wrong (``impossible'') examples, and \citet{mania2019model} show that errors of stronger ImageNet models are largely contained in those of weaker ones. We build on this in three ways. First, we measure how the suite-wide intersection relates to pairwise agreement across all model subsets, and how it behaves under controlled corruption. Second, we compare it to class-conditional nulls that separate class difficulty from image-level dependence; the naive marginal null proves too weak. Third, we audit the universal set with a blind protocol, two annotators and a control sample of ordinary errors, which supports a statement about whether universal failures differ from other errors and not only a description of them. ImageNet-A \citep{hendrycks2021natural} uses failure of one model as a dataset-construction filter; we treat suite-wide failure as the measured quantity.

\section{Terminology and Problem Formulation}
\label{sec:formulation}

\subsection{Failure Sets and Universal Failure}
Let $D=\{(x_i,y_i)\}_{i=1}^N$ be a dataset and $\{f_1,\ldots,f_M\}$ a suite of $M$ classifiers. Define $c_{im}=\mathbb{1}[f_m(x_i)=y_i]$ and $e_{im}=1-c_{im}$. Model $m$'s failure set is $E_m=\{x_i:e_{im}=1\}$, and
\begin{equation}
E_{\text{univ}}=\bigcap_{m=1}^M E_m,\qquad U=\frac{|E_{\text{univ}}|}{N}.
\end{equation}
An image is a \emph{universal failure} when every model misclassifies it. This does not mean the models agree on the wrong label; we measure that separately (Section~\ref{sec:tail}).

\subsection{Wrongness Distribution}
Let $w_i=\sum_m e_{im}\in\{0,\ldots,M\}$. Then $U=\frac1N\sum_i\mathbb{1}[w_i=M]$, and the distribution of $w_i$ runs from failures specific to one model to failures shared by the whole suite.

\subsection{Null Models}
\label{sec:nulls}
All three nulls assume independence \emph{between models}; they differ in what they condition on.

\paragraph{Naive null.} With $p_m=\frac1N\sum_ie_{im}$, $U_{\text{naive}}=\prod_mp_m$. It treats all images as equally hard, which is a very weak baseline; we report it for reference only.

\paragraph{Class-conditional null.} With $p_{m,c}$ the error rate of model $m$ on class $c$ and $N_c$ the class size,
\begin{equation}
U_{\text{class}}=\sum_c\frac{N_c}{N}\prod_{m=1}^Mp_{m,c}.
\end{equation}
This is the expected $U$ if models failed independently given each image's class. It is our primary null, and we report the enrichment $R=U/U_{\text{class}}$. Since the plug-in rates $p_{m,c}$ are noisy, and the product is zero whenever one model has no error in a class, we also report $R$ with smoothed rates $\tilde p_{m,c}=(k_{m,c}+a)/(N_c+2a)$ for $a\in\{0.5,1\}$, where $k_{m,c}=N_cp_{m,c}$ is the number of errors of model $m$ on class $c$.

\paragraph{Class-stratified permutation null.} We permute each model's correctness vector independently \emph{within each class}, which preserves every $p_{m,c}$, and recompute $U$ over $B=10{,}000$ permutations. The class-conditional prediction for the full wrongness histogram is the mixture over classes of Poisson-binomial distributions with parameters $\{p_{1,c},\dots,p_{M,c}\}$ (weights $N_c/N$); we compare it with the observed histogram by total variation distance $\mathrm{TV}=\tfrac12\sum_{w=0}^{M}|P(w)-Q(w)|$.

\subsection{Pairwise Consistency and Model Subsets}
For a subset $S\subseteq\{1,\dots,M\}$ let $U_S=\frac1N\bigl|\bigcap_{m\in S}E_m\bigr|$, and let $\bar\kappa_S$ be the mean pairwise Cohen's $\kappa$ between the correctness indicators of its models. Since $U_S$ cannot grow when a model is added, we enumerate all $4{,}083$ subsets of sizes 2 to 12 and regress $U_S$ on $\bar\kappa_S$ and $|S|$. Note that $\bar\kappa_S$ depends only on marginal error rates and pairwise co-failures $\mathbb E[e_{im}e_{im'}]$, whereas $U_S=\mathbb E[\prod_{m\in S}e_{im}]$ is the $|S|$-th joint moment, so the two are related but $\bar\kappa_S$ does not determine $U_S$.

\subsection{Class-Level Concentration}
Let $B_m^{(K)}$ be model $m$'s $K$ lowest-accuracy classes and $B_{\text{univ}}^{(K)}=\bigcap_mB_m^{(K)}$. Ties are broken by class index (``stable''); we also report independent random tie-breaking per model and a tie-inclusive variant. To describe how universal failures spread over classes we use the Gini coefficient of the per-class universal-failure counts $u_c$ (the standard normalisation $\sum_{c,c'}|u_c-u_{c'}|/(2C\sum_cu_c)$ over $C=1{,}000$ classes). Its null is obtained by drawing per-class counts $u_c\sim\mathrm{Binomial}(N_c,\prod_m\tilde p_{m,c})$, and, as a second null, by distributing the observed total number of universal failures over classes with probabilities proportional to $\prod_m\tilde p_{m,c}$ (multinomial). Zero-failure classes are included (1{,}000 classes).

\section{Experimental Setup}
\label{sec:setup}

\subsection{Model Suite}
The suite contains ResNet-50 V1 and V2 \citep{he2016deep}, ResNet-101 (V1 weights), ConvNeXt-T and -S \citep{liu2022convnext}, EfficientNet-B0 and -B4 \citep{tan2019efficientnet}, ViT-B/16 and ViT-L/16 \citep{dosovitskiy2021vit}, Swin-T \citep{liu2021swin}, MaxViT-T \citep{tu2022maxvit}, and ViT-B/16 SWAG \citep{singh2022revisiting} (torchvision's linear-probe checkpoint). Three pairs give controlled contrasts: ResNet-50 V1/V2 (training recipe), EfficientNet-B0/B4 (scale), supervised/SWAG ViT-B/16 (pretraining).

\subsection{Datasets}
\paragraph{Clean ImageNet.} All 50{,}000 validation images \citep{russakovsky2015imagenet} and all twelve models, with labels mapped through WNIDs and checked against the stored logits (ties among float16 logits are broken by lowest index).

\paragraph{ImageNet-C.} We re-ran inference on 15 corruptions \citep{hendrycks2019benchmarking} at severities 1, 3 and 5 (45 conditions), using each checkpoint's torchvision resize and crop sizes (bilinear interpolation, as in the clean evaluation). Each condition uses the same class-balanced 10{,}000-image subset (10 per class, seed 42) and a \emph{7-model suite}: ResNet-50 V1, ResNet-50 V2, ConvNeXt-S, EfficientNet-B4, MaxViT-T, Swin-T and supervised ViT-B/16, chosen to span architectures within a compute budget (ResNet-101, ConvNeXt-T, EfficientNet-B0 and ViT-L/16 were not run on ImageNet-C). All seven models are evaluated on every condition, including noise, so suites are matched across conditions. SWAG is analyzed separately (Section~\ref{sec:swag}). Clean baselines for ImageNet-C use the same 10{,}000 images and seven models. As a check, for the 36 non-noise conditions (where previously stored full-set error rates exist) our error rates agree with them within three binomial standard errors in all 252 model--condition pairs (mean absolute gap $0.22$ points, maximum $1.11$).

\paragraph{Natural shifts.} ImageNet-V2 (10{,}000 images), ImageNet-A (7{,}500) and ImageNet-R (30{,}000). For A and R we report the 200-class protocol (logits restricted to the 200 classes of each benchmark) and the unmasked 1000-way results. As clean reference for each benchmark we use the 10{,}000 clean validation images of its 200 classes, evaluated either with the logits restricted to those classes (``logit masking'') or with the standard 1000-way argmax (``class subsetting'').

\subsection{Manual Audit Protocol}
\label{sec:auditprotocol}
The audit has 300 images: 150 universal failures drawn uniformly at random (seed 42) and a control sample of 150 non-universal errors (images with $1\le w_i\le11$, drawn uniformly from that pool, seed 43), shuffled with seed 44. We did not stratify by class, so the comparison is between universal failures and errors as they occur. \emph{Both} annotators labeled all 300 images independently, seeing only the image and its ImageNet label, with no model predictions, group or wrongness. Categories: (a) confusable or fine-grained pair, (b) multi-label (another prominent valid ImageNet object competes with the label), (c) mislabeled, (d) hard but valid. The artifact rate is $a\cup b\cup c$. Disagreements were resolved jointly by the two annotators, still blind to group. We report agreement before adjudication, Wilson 95\% intervals and Fisher's exact test (universal vs.\ control). Categories are rubric judgments, not ground truth. The two annotators were author and an independent researcher not involved in model evaluation.

\subsection{Uncertainty and Reproducibility}
Intervals are 95\% percentile bootstrap intervals ($B=1{,}000$), resampling images within class for the clean enrichment, and with $B=500$ for ImageNet-C class-level statistics. Subset-regression statistics are reported as effect sizes only, since subsets overlap and standard $p$-values are invalid. Seeds are fixed throughout. Code, per-image correctness matrices for all conditions, and the audit protocol and rubric (without the answer key or annotator labels) are available at \url{https://github.com/CodeNinjaSarthak/imagenet-failure-universality}.

\section{Results}
\label{sec:results}

\subsection{Shared Failure on Clean ImageNet}
\begin{figure}[t]
\centering
\includegraphics[width=0.6\linewidth]{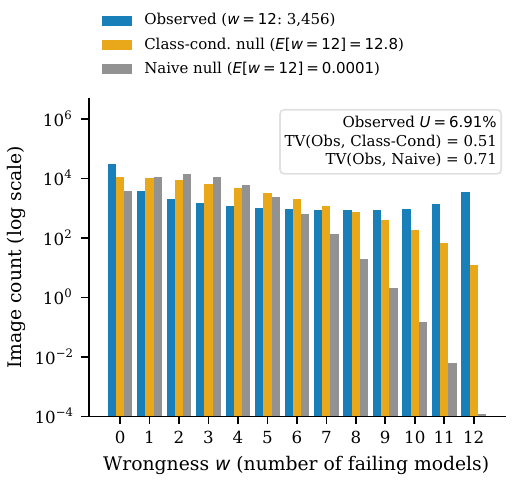}
\caption{Wrongness-count distribution on ImageNet validation (twelve models; log scale) with the class-conditional and naive expected distributions. Observed $w=12$: 3{,}456 images versus about 13 expected under the class-conditional null.}
\label{fig:wrongness-hist}
\end{figure}

$3{,}456$ of $50{,}000$ validation images ($U=6.91\%$, 95\% CI $6.71$--$7.12\%$) are misclassified by all twelve models, and $30{,}842$ ($61.68\%$) are classified correctly by all. Most images lie at the two extremes of the wrongness histogram (Figure~\ref{fig:wrongness-hist}). Mean pairwise $\kappa$ is $0.657$ (95\% CI $0.653$--$0.662$).

\subsection{How Much Overlap Does Class Difficulty Explain?}
\label{sec:nullresults}
Against the naive null ($U_{\text{naive}}=2.4\times10^{-9}$) the enrichment is $2.9\times10^7$; this mostly reflects the weakness of that null, so we do not treat it as evidence. Conditioning on class difficulty gives $U_{\text{class}}=2.56\times10^{-4}$, about 13 expected universal failures against 3{,}456 observed: an enrichment of about $270\times$ ($289\times$ and $308\times$ with Jeffreys and Laplace smoothing; $9.8\%$ of classes have a zero plug-in product). Smoothing raises $R$ because it shrinks the error rates of the hardest classes, which dominate $U_{\text{class}}$, more than it lifts the zero-product classes. The class-stratified bootstrap interval is $131$--$320\times$ ($B=1{,}000$); the bootstrap mean ($\approx 211\times$) lies below the point estimate. Resampling images jointly across models preserves their positive dependence, which inflates the bootstrap value of the independence null $U^*_{\text{class}}$ and lowers the ratio, so we regard the interval as indicative only. The class-stratified permutation null agrees ($U_{\text{perm}}=2.56\times10^{-4}$; none of 10{,}000 permutations reached the observed value, $p<10^{-4}$). The wrongness histogram is also far from the class-conditional prediction (TV distance $0.51$, against $0.71$ for the naive null). Class difficulty therefore explains part of the overlap, but a large excess remains: models fail on the same individual images beyond what an image's class predicts. As with any independence null, this does not identify \emph{why}. The enrichment depends on suite size: over all $4{,}083$ subsets, the mean $R$ is $2.4\times$ for pairs, $9.9\times$ at $M{=}4$, $44\times$ at $M{=}7$, $138\times$ at $M{=}10$ and $270\times$ at $M{=}12$ (Appendix~\ref{app:modelcount}). This is because the independence null shrinks geometrically with $M$, while $U$ falls only from $13.9\%$ to $6.9\%$. We therefore report $270\times$ as the value for this twelve-model suite, not as a fixed property. The result is not driven by same-family redundancy: across the $24$ seven-model suites with one model per family (ResNet, ConvNeXt, EfficientNet, ViT, Swin, MaxViT, SWAG), $R$ has mean $44.0\times$ (range $40.8$--$47.6\times$), close to the mean over all seven-model subsets ($44.2\times$).

\subsection{Does Pairwise Agreement Capture Universal Failure?}
\label{sec:kappa}
Across the $4{,}083$ subsets, $\bar\kappa_S$ predicts $U_S$ once suite size is controlled: the partial correlation is $\rho(U,\bar\kappa\mid|S|)=0.61$ (bootstrap 95\% CI $0.59$--$0.64$, resampling subsets as rows), and the regression $U=-0.003+0.204\,\bar\kappa-0.0065\,|S|$ has $R^2=0.79$. Within subset sizes 6 to 11 (the sizes with enough subsets for a stable estimate), the Spearman correlation between $\bar\kappa$ and $U$ is $0.50$--$0.72$ (effect sizes only, since subsets overlap). The association is not explained by the best single model: controlling for size (as fixed effects) and the smallest single-model error rate in the subset, the partial correlation is $0.76$ (bootstrap 95\% CI $0.75$--$0.77$, resampling subsets as rows; since subsets overlap, this understates the uncertainty), and adding $\bar\kappa$ raises $R^2$ from $0.76$ to $0.90$. We therefore do not claim that pairwise agreement misses universal failure. What $U$ adds is a directly interpretable suite-level count with its own null, which $\bar\kappa$ does not provide (Figure~\ref{fig:kappa-U}, Appendix~\ref{app:pairwise}).

\subsection{Universal Failure Under Corruption}
\label{sec:corruption}
\begin{figure}[t]
\centering
\includegraphics[width=0.5\linewidth]{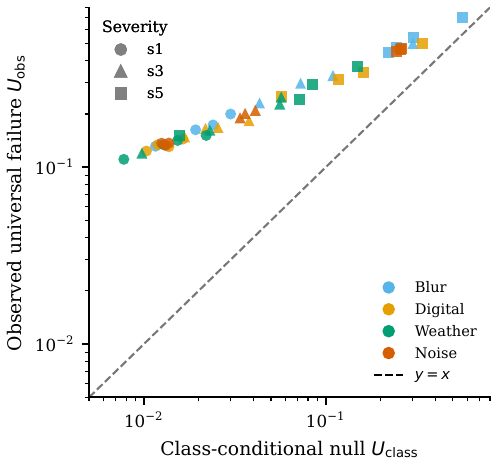}
\caption{Observed universal-failure rate versus the class-conditional null across the 45 ImageNet-C conditions (log--log; dashed line $y=x$). Colour: corruption family; marker: severity.}
\label{fig:null-imagenetc}
\end{figure}

\begin{figure}[t]
\centering
\includegraphics[width=\linewidth]{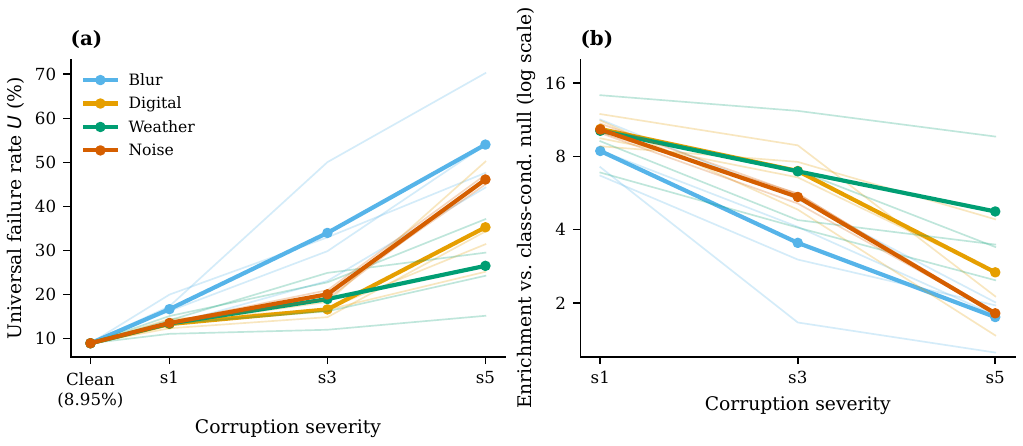}
\caption{(a) Universal-failure rate and (b) enrichment over the class-conditional null (log scale) versus severity for the 15 corruptions (thin lines) and family means (bold). The leftmost point in (a) is the matched clean baseline (8.95\%).}
\label{fig:severity}
\end{figure}

On the matched seven-model suite and 10{,}000-image subset, clean $U$ is $8.95\%$. Averaged over the 15 corruptions it is $14.3\%$ (range $11.1$--$20.0\%$) at severity 1, $22.6\%$ ($12.0$--$50.1\%$) at severity 3 and $40.1\%$ ($15.2$--$70.3\%$) at severity 5 (Figure~\ref{fig:severity}a; Table~\ref{tab:corruption}, Appendix~\ref{app:corruption}). Mean pairwise $\kappa$ across conditions ranges from $0.36$ to $0.68$. Enrichment over the class-conditional null exceeds one in all 45 conditions (range $1.25\times$--$14.3\times$, median $5.6\times$; Figure~\ref{fig:null-imagenetc}) and falls with severity (Figure~\ref{fig:severity}b; e.g.\ defocus blur: $8.5\times$, $4.1\times$, $1.8\times$). With smoothed rates the minimum over conditions rises to $1.70\times$ (Jeffreys) and $2.22\times$ (Laplace), so the conclusion does not depend on zero-product classes. This is expected: as marginal error grows the null approaches ``everything fails'', and $R$ is bounded above by $\min_m p_m/U_{\text{class}}$, so low values at high severity partly reflect this ceiling rather than weaker dependence; mild corruptions show the clearest dependence beyond class difficulty. These are means over corruption types, not pooled over images, and use a different suite and image subset from the clean twelve-model number.

\subsection{Class-Level Concentration}
\label{sec:dissociation}
One might expect that as image-level $U$ rises with severity, the set of universally hard classes shrinks or grows in step. With matched suites, a class-conditional null and a sweep over $K$, the class-level picture is weak and partly mechanical.

\begin{figure}[t]
\centering
\includegraphics[width=\linewidth]{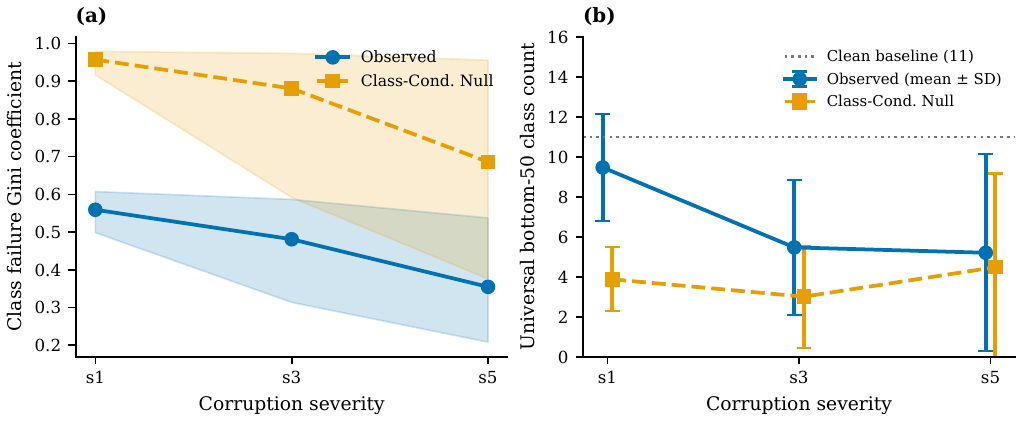}
\caption{(a) Gini coefficient of universal failures over classes (mean, shaded min--max over the 15 corruptions) and (b) number of universal bottom-50 classes (mean $\pm$ SD over corruptions), observed versus class-conditional null, by severity. The dotted line is the matched clean value (11).}
\label{fig:concentration}
\end{figure}

\paragraph{Failure is less concentrated than the null predicts.} In all 45 conditions the observed Gini coefficient of universal failures over classes is far below the binomial null (Figure~\ref{fig:concentration}a; mean observed $0.56$ vs.\ mean null $0.96$ at severity 1; $0.35$ vs.\ $0.69$ at severity 5; plug-in and $a=0.5$ rates agree to two decimals). The same holds against a multinomial null with the observed total number of failures ($0.94$ and $0.68$), and with smoothed rates, and on clean ImageNet with 50 images per class ($0.56$ vs.\ $0.99$). Universal failures are spread over more classes than independence given class difficulty would produce. Both nulls have few expected failures per class at 10 images per class, which pushes their Gini towards one, so we read this descriptively and do not treat the gap as a headline result.

\paragraph{The bottom-50 count.} On the matched clean baseline 11 classes lie in every model's bottom 50. The mean over corruptions is $9.5$, $5.5$ and $5.2$ at severities 1, 3 and 5, against null means of $3.9$, $3.0$ and $4.5$ (Figure~\ref{fig:concentration}b). The observed count exceeds the null at severity 1 and converges to the null level at severity 5, where the null is roughly flat across severities. Observed and null counts both use stable tie-breaking. Under independent random tie-breaking the severity-5 observed mean falls to $1.1$ classes against a null of $0.36$ (stable: $5.2$ vs.\ $4.5$; tie-inclusive: $39$ vs.\ $47$), so at high severity the stable count is inflated by ties. At severities 1 and 3 the observed count exceeds the null under all three rules; at severity 5 it does not under any of them. The count is also not uniform across conditions (e.g.\ zoom blur severity 5: 16 classes with stable ties) or across $K$ (Table~\ref{tab:ksweep}, Appendix~\ref{app:ksweep}). We therefore report the image- versus class-level contrast as a descriptive observation, not a headline result. At severities 3 and 5 the observed and null spreads overlap, so the observed count is not distinguishable from the null there.

\subsection{What Is in the Universal-Failure Tail?}
\label{sec:tail}

\begin{figure}[t]
\centering
\includegraphics[width=\linewidth]{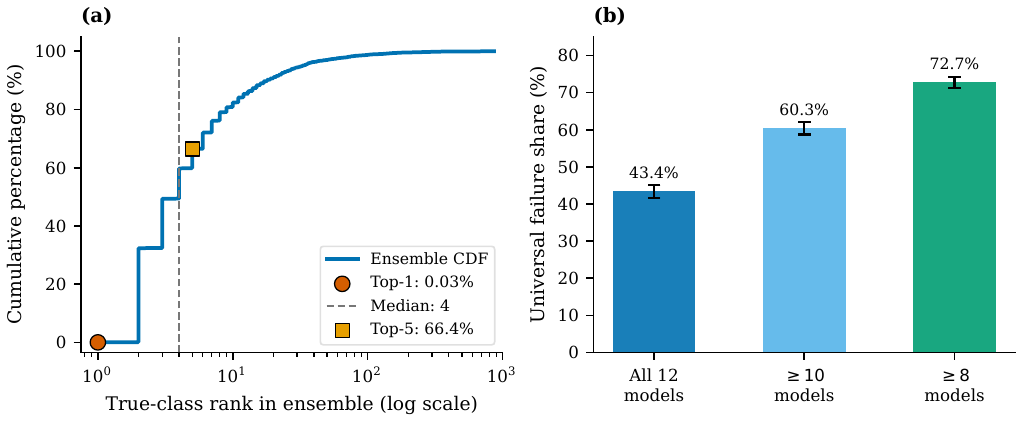}
\caption{(a) Distribution of the true-class rank in the twelve-model ensemble for the 3{,}456 universal failures. (b) Fraction of universal failures on which all twelve, at least ten, and at least eight models predict the same wrong class (bootstrap 95\% CIs).}
\label{fig:tail}
\end{figure}

\paragraph{Ensembling.} Averaging logits or softmax over all twelve models recovers $1$ of $3{,}456$ universal failures at top-1 ($0.03\%$, 95\% CI $0.00$--$0.09\%$). The majority also overrules the few models that are right: on images where exactly one or two models are correct ($w=11$: $1{,}356$ images; $w=10$: $963$), the logit ensemble is correct on only $1.3\%$ and $4.6\%$. Universal failures make up $44.5\%$ of the logit ensemble's own top-1 errors ($44.7\%$ for softmax). The true class is often highly ranked: it is in the ensemble's top five for $63.8\%$ (softmax) to $66.4\%$ (logit) of universal failures, with median rank 4 (IQR $2$--$7$, 90th percentile 18; Figure~\ref{fig:tail}a). This is, however, lower than for the ensemble's other errors, for which the true class is in the top five for $94.4\%$ (logit; $98.0\%$ softmax) with median rank 2, so universal failures are not simply near-misses.

\paragraph{Agreement on the wrong label.} For $43.4\%$ of universal failures (95\% CI $41.7$--$45.0\%$) all twelve models predict the same wrong class; for $60.3\%$ at least ten do, and for $72.7\%$ at least eight (Figure~\ref{fig:tail}b).
This shared, systematic confusion, rather than a close true-class rank, is the clearest sign that universal failures reflect something common to the models or the labels.

\paragraph{Blind audit.} Before adjudication the annotators agreed on $75.7\%$ of the 300 images (Cohen's $\kappa=0.62$ over four categories, $0.60$ for artifact vs.\ hard-but-valid). After adjudicating the 73 disagreements (Table~\ref{tab:audit}), $56.7\%$ of universal failures (Wilson 95\% CI $48.7$--$64.3\%$) involve a label-space artifact, against $34.0\%$ ($26.9$--$41.9\%$) of control errors (odds ratio $2.5$, Fisher $p=1.2\times10^{-4}$). Excluding confusable pairs, multi-label and mislabeled cases (b+c) account for $26.7\%$ ($40/150$) of universal failures versus $11.3\%$ ($17/150$) of control errors (odds ratio $2.8$, Fisher $p=1.1\times10^{-3}$), so the gap does not depend on counting confusable pairs as artifacts. The remaining $43.3\%$ of universal failures are hard-but-valid. Universal failures therefore involve label ambiguity more often than ordinary errors, mostly multi-label and confusable cases, but a large minority are unambiguous and even ordinary errors are artifact-like about a third of the time. Most disagreements (60 of 73) were between (a)/(b) and (d), i.e.\ about the multi-label and confusable boundary. Before adjudication, each annotator alone shows the gap: $62.0\%$ vs.\ $44.0\%$ (annotator 1; Fisher $p=0.003$) and $48.7\%$ vs.\ $32.7\%$ (annotator 2; $p=0.007$). The artifact rate of the control errors does not depend on how many models fail ($39\%$, $29\%$, $32\%$ for $w\in[1,3]$, $[4,7]$, $[8,11]$; $n=64,49,37$). One confound remains: universal-failure items lie more often in the 12-model universal bottom-50 classes than control items ($24\%$ vs.\ $10\%$ of audited classes), so part of the gap may reflect class-level taxonomy (e.g.\ fine-grained classes) rather than image-level failure. Only 23 universal items share a class with a control item, too few for a class-matched comparison.

\begin{table}[t]
\centering
\caption{Blind audit after adjudication ($N=150$ per group), with Wilson 95\% intervals for the artifact row.}
\label{tab:audit}
\begin{tabular}{lcc}
\toprule
Category & Universal failures & Control errors \\
\midrule
(a) Confusable pair & 30.0\% (45) & 22.7\% (34) \\
(b) Multi-label & 16.7\% (25) & 6.7\% (10) \\
(c) Mislabeled & 10.0\% (15) & 4.7\% (7) \\
(d) Hard but valid & 43.3\% (65) & 66.0\% (99) \\
\midrule
Artifact (a+b+c) & \textbf{56.7\%} [48.7, 64.3] & \textbf{34.0\%} [26.9, 41.9] \\
\bottomrule
\end{tabular}
\end{table}

\subsection{Calibration and Selective Prediction}
\label{sec:additional}
\begin{figure}[t]
\centering
\includegraphics[width=\linewidth]{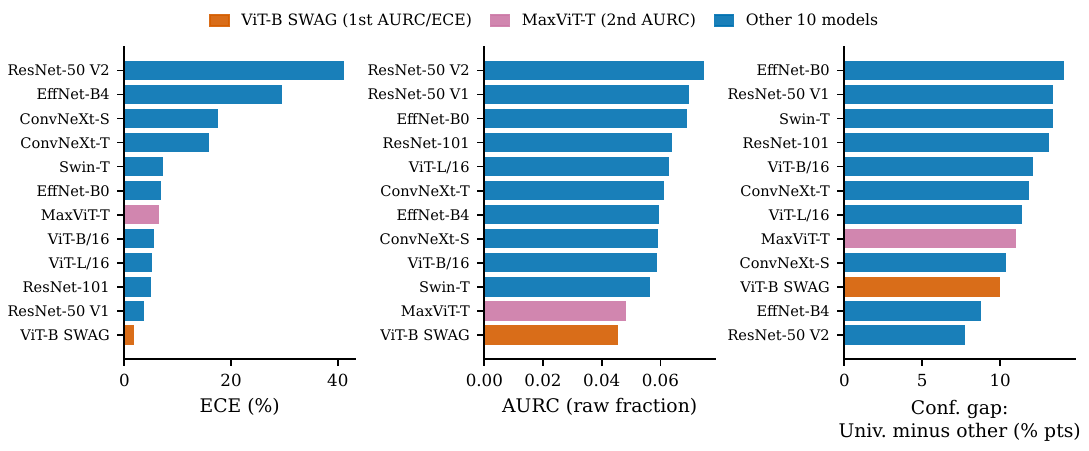}
\caption{Clean-ImageNet ECE, AURC (raw risk fraction), and mean confidence gap (universal failures minus other errors, restricted to images each model got wrong) for the twelve models. Highlighted bars mark the top two selective-prediction models (ViT-B/16 SWAG in orange, 1st on ECE and AURC; MaxViT-T in pink, 2nd on AURC).}
\label{fig:calibration}
\end{figure}

Results for all twelve models are in Table~\ref{tab:calibration} (Appendix~\ref{app:calibration}). SWAG ranks 1st of 12 on both ECE ($1.7\%$) and AURC; MaxViT-T ranks 6th by ECE ($6.6\%$) and 2nd by AURC. ResNet-50 V2 and EfficientNet-B4 have large ECE ($41.2\%$, $29.5\%$), which reflects under-confidence: a single temperature fit on 10{,}000 images ($T=0.62$ and $0.69$) reduces ECE on the other 40{,}000 to $3.3\%$ and $3.5\%$. Restricted to the images each model itself got wrong, all twelve models assign higher confidence to universal failures than to their other errors, before and after temperature scaling (Figure~\ref{fig:calibration}; AUROC for higher confidence $0.62$--$0.68$), so confidence does not help flag these images. Temperature scaling changes ECE and the size of the gap but not its sign. Temperature-normalizing logits before averaging leaves ensemble recovery unchanged (top-5 $66.7\%$ vs.\ $66.4\%$; temperatures were fit on a 10{,}000-image split for all twelve models). We have not tested whether this relates to the label-space ambiguity found in the audit.

\subsection{Pretraining and Failure Structure: A SWAG Case Study}
\label{sec:swag}
\begin{figure}[t]
\centering
\includegraphics[width=\linewidth]{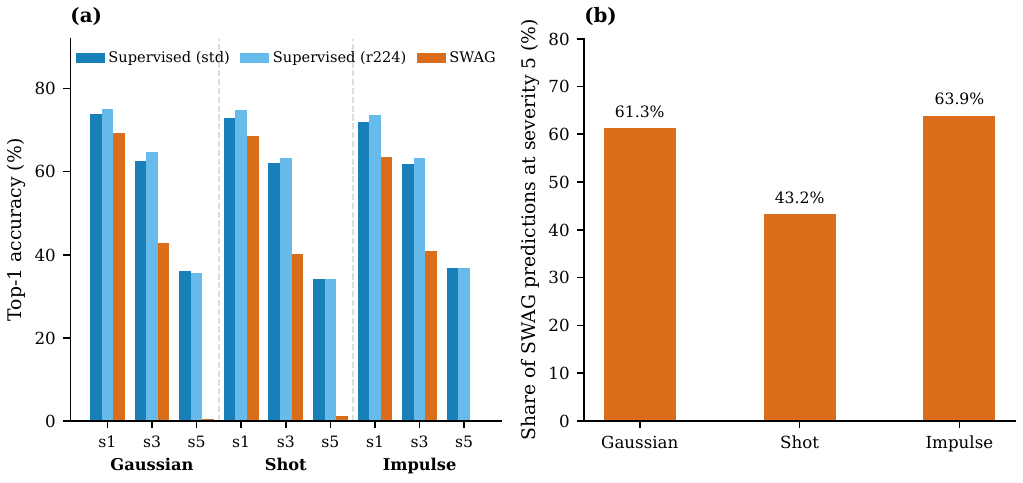}
\caption{(a) Accuracy of supervised ViT-B/16, supervised ViT-B/16 with SWAG preprocessing (r224), and SWAG on the nine noise conditions. (b) Share of SWAG predictions assigned to ``honeycomb'' at severity 5.}
\label{fig:swag}
\end{figure}

We compare three ViT-B/16 variants on the three noise corruptions (10{,}000-image subset): supervised weights with their own preprocessing (Resize 256, bilinear), the same weights with SWAG's preprocessing (Resize 224, bicubic), and the SWAG linear-probe checkpoint. Changing the supervised model's preprocessing shifts accuracy by $+1$ to $+2$ points at severities 1 and 3 and about $0$ at severity 5. SWAG's accuracy is lower than the preprocessing-matched supervised model by $5.8$--$9.9$ points at severity 1, $22$--$23$ at severity 3 and $33$--$37$ at severity 5. SWAG is thus worse than both supervised variants at every noise level (Figure~\ref{fig:swag}a), so the collapse is not a preprocessing artifact, even though SWAG is better on ImageNet-A and R. At severity 5, SWAG's accuracy on Gaussian/shot/impulse noise is $0.51/1.13/0.31\%$ and a single class (``honeycomb'') accounts for $61.3/43.2/63.9\%$ of its predictions (Figure~\ref{fig:swag}b; 66 to 214 distinct classes, versus more than 980 for the supervised variants, whose top-class share is below $7.2\%$). We keep SWAG out of the headline ImageNet-C suite because at severity 5 it fails on more than 99\% of images, which makes the intersection degenerate. This is a two-checkpoint case study; we do not claim weakly-supervised pretraining in general behaves this way. The attractor is not a head-bias artifact: the bias and weight norm of the honeycomb unit are unremarkable among the 1{,}000 classes (bias $z=1.4$). It is input-driven: the mean honeycomb logit rises from $1.0$ on clean images to $7.8$ on severity-5 Gaussian noise (500 images), where the class is top-1 for $77.8\%$ of images; the supervised ViT-B/16 shows no such behaviour. We have not identified why the frozen features map noise to this class.

\subsection{Natural Distribution Shifts}
\label{sec:natural}
On ImageNet-V2, $U=12.84\%$ (twelve models, mean $\bar\kappa=0.68$). Under the 200-class protocol, $U=29.5\%$ on ImageNet-A and $15.4\%$ on ImageNet-R (unmasked 1000-way: $52.7\%$ and $32.0\%$). SWAG's masked accuracy is $55.5\%$ on A and $76.4\%$ on R. ImageNet-A was filtered adversarially against ResNet-50 \citep{hendrycks2021natural}, which is wrong on essentially all of it ($0.03\%$ masked accuracy), so ResNet-50 V1 contributes almost nothing to the intersection there; excluding it changes nothing for A ($29.5\%$) and little for R ($15.6\%$). Against the class-conditional null, enrichment (twelve models) is $30\times$ on ImageNet-V2, $3.4\times$ on ImageNet-A and $11.4\times$ on ImageNet-R under the 200-class protocol (plug-in rates; $1.7\times$ and $4.9\times$ for the unmasked 1000-way A and R), and the same ordering holds with smoothed rates. Excluding ResNet-50 V1 gives $3.4\times$ (A) and $10.5\times$ (R) under the 200-class protocol. For reference, clean ImageNet restricted to the 200 classes of A and R has $U=1.0\%$ and $1.2\%$ under logit masking ($5.0\%$ and $4.8\%$ with class subsetting). Per-model accuracies under both protocols are in Appendix~\ref{app:natural}.

\section{Limitations}
\label{sec:limitations}

\paragraph{Suite dependence.} Results describe twelve widely used checkpoints on ImageNet-family benchmarks. $U$ is an intersection and depends on suite composition; a universal failure means ``hard for every model in this suite'', not impossible for any classifier.

\paragraph{Nulls do not identify causes.} Enrichment over the class-conditional null shows dependence beyond class difficulty; it does not say whether the cause is shared architecture, pretraining data, annotation problems or something else. The null conditions only on class.

\paragraph{ImageNet-C subset and suite.} Corruption results use 10{,}000 images (10 per class), seven models, and severities 1, 3 and 5 only. Per-class accuracies are coarse, which limits class-level statistics; the bottom-$K$ count depends on tie-breaking and the Gini null on the 10-image-per-class resolution (Section~\ref{sec:dissociation}). The enrichment bootstrap is biased low (Section~\ref{sec:nullresults}). Corruption numbers are not directly comparable to the twelve-model clean rate.

\paragraph{Audit.} Two annotators labeled all images, but adjudication was a joint session, so adjudicated labels are not independent. Agreement was substantial, not high ($\kappa=0.62$), and disagreements concentrated on the multi-label boundary. Categories are rubric judgments. The control sample is non-universal errors, not random images, and the audit is small (150 per group); we do not cross-reference the universal set with full-dataset multi-label or label-error annotations such as ImageNet-ReaL \citep{beyer2020done} or confident learning \citep{northcutt2021pervasive}, which would be a natural extension.

\paragraph{SWAG.} One weakly-supervised checkpoint on one architecture; mechanisms are not tested. CLIP \citep{radford2021clip} or DINOv2 \citep{oquab2024dinov2} probes are left to future work.

\paragraph{Confidence.} Calibration and AURC use softmax confidence of released checkpoints, with a single temperature as the only recalibration; we did not apply per-sample logit normalisation \citep{cattelan2024fix} or report excess AURC, so recipe-induced logit-norm effects are not excluded.

\section{Conclusion}
We measured how much failure twelve ImageNet classifiers share. $6.91\%$ of validation images are misclassified by every model, about $270\times$ more than a class-conditional independence null predicts, and the excess persists across 45 ImageNet-C conditions on a matched suite. Universal failures are not recovered by ensembling, are ranked lower by the ensemble than its other errors, and involve label-space ambiguity more often than ordinary errors ($56.7\%$ vs.\ $34.0\%$), though most are not simply mislabeled. Pairwise agreement predicts $U$ across subsets; $U$ complements it as an interpretable suite-level quantity. Universal-failure sets give a reusable pool for dataset auditing and for targeted data collection, with the caveat that over half of them involve label-space ambiguity, so some may not be resolvable by better models. We release the toolkit at \url{https://github.com/CodeNinjaSarthak/imagenet-failure-universality} so the same measurements can be applied to other suites and benchmarks.

\subsubsection*{Broader Impact Statement}
This is an empirical study of public pretrained models and benchmarks. It involves a small manual annotation exercise by two annotators on public images. Universal-failure sets could be used to construct hard-example subsets, similar in spirit to ImageNet-A; we regard this as an auditing use rather than an attack on a deployed system.

\bibliography{main}
\bibliographystyle{tmlr}

\appendix
\section{Model-Count Sensitivity}
\label{app:modelcount}
\begin{figure}[!htbp]
\centering
\includegraphics[width=0.5\linewidth]{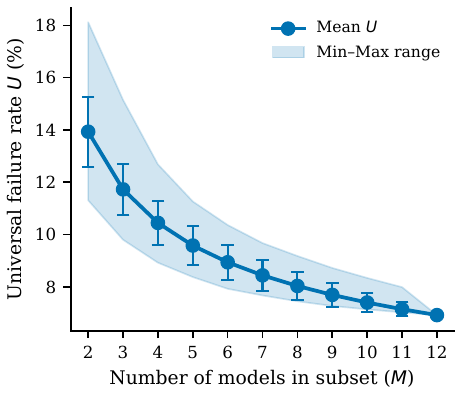}
\caption{Universal-failure rate versus suite size over all $4{,}083$ subsets (mean, $\pm1$ SD, min--max).}
\label{fig:modelcount}
\end{figure}

\begin{figure}[!htbp]
\centering
\includegraphics[width=\linewidth]{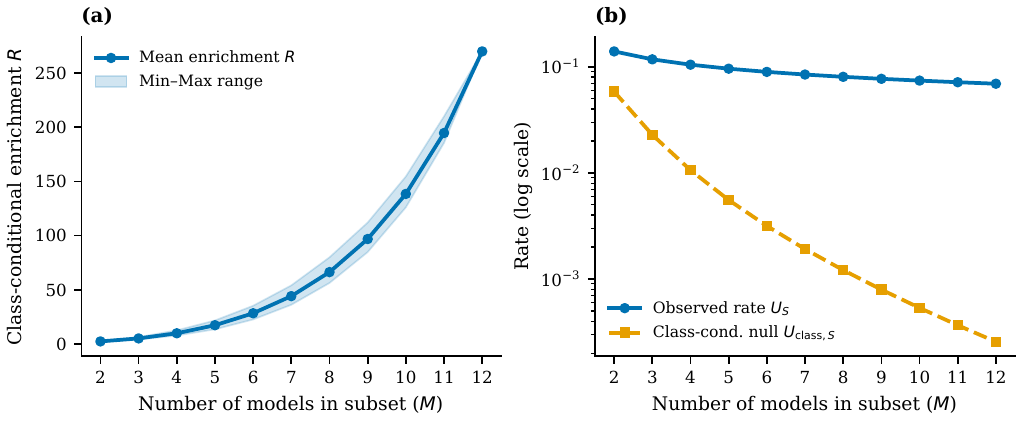}
\caption{(a) Class-conditional enrichment $R=U_S/U_{\text{class},S}$ (mean, min--max) and (b) observed universal-failure rate $U_S$ versus class-conditional null $U_{\text{class},S}$ (log scale) against suite size $M$ over all $4{,}083$ subsets.}
\label{fig:enrich-M}
\end{figure}

Mean $U$ falls from $13.93\%$ at two models to $6.91\%$ at twelve (Figure~\ref{fig:modelcount}); the shaded band is the min--max over all subsets of each size.
Class-conditional enrichment over the same subsets grows from $2.4\times$ at $M{=}2$ to $270\times$ at $M{=}12$ because the independence null decays geometrically with $M$, while $U$ falls only from $13.9\%$ to $6.9\%$ (Figure~\ref{fig:enrich-M}).

\FloatBarrier

\section{Pairwise Consistency}
\label{app:pairwise}
\begin{figure}[!htbp]
\centering
\includegraphics[width=0.5\linewidth]{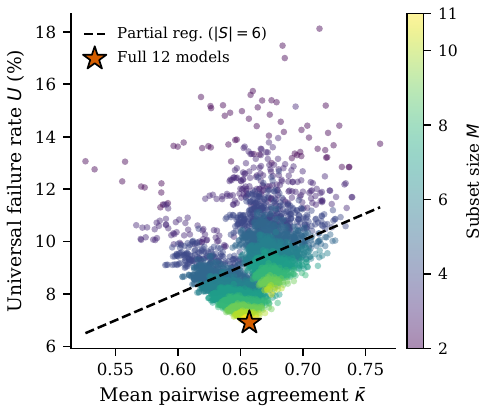}
\caption{Mean pairwise $\kappa$ versus $U$ over all $4{,}083$ subsets, coloured by size, with the partial regression line at $|S|=6$; the colour bar spans sizes 2--11 and the star is the full twelve-model suite ($|S|=12$).}
\label{fig:kappa-U}
\end{figure}

\begin{figure}[!htbp]
\centering
\includegraphics[width=0.55\linewidth]{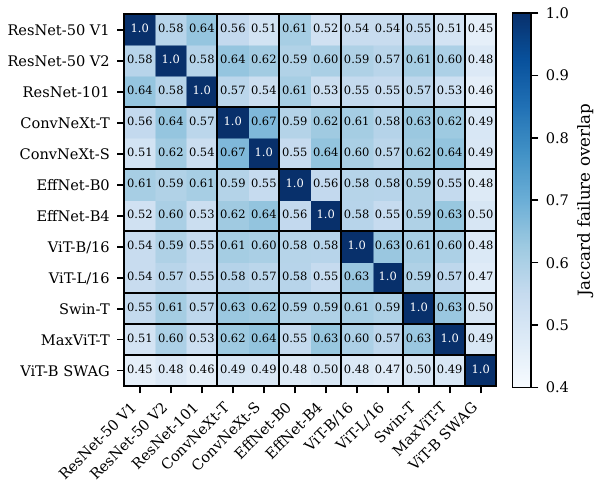}
\caption{Pairwise Jaccard similarity of failure sets for the twelve models, grouped by family.}
\label{fig:jaccard}
\end{figure}

Figure~\ref{fig:kappa-U} shows the $\bar\kappa$--$U$ scatter over all subsets, and Figure~\ref{fig:jaccard} the pairwise Jaccard matrix of failure sets.
Across the 66 model pairs, mean Jaccard similarity of failure sets is $0.568$ (range $0.453$--$0.670$) and mean containment, $|E_a\cap E_b|/\min(|E_a|,|E_b|)$, is $0.782$. Of $115{,}735$ individual errors, $96.7\%$ fall on images missed by at least two models and $3.3\%$ on images missed by exactly one.

\FloatBarrier

\FloatBarrier

\clearpage
\section{ImageNet-C Per-Condition Results}
\label{app:corruption}

\begin{table}[!htbp]
\centering
\caption{Universal-failure rate $U$ (\%) and enrichment over the class-conditional null for the seven-model suite on 10{,}000 images. Clean matched $U=8.95\%$.}
\label{tab:corruption}
\small
\begin{tabular}{lcccccc}
\toprule
 & \multicolumn{3}{c}{$U$ (\%)} & \multicolumn{3}{c}{Enrichment ($\times$)} \\
Corruption & s1 & s3 & s5 & s1 & s3 & s5 \\
\midrule
Defocus blur & 16.3 & 29.9 & 54.0 & 8.5 & 4.1 & 1.8 \\
Glass blur & 17.3 & 50.1 & 70.3 & 7.2 & 1.7 & 1.2 \\
Motion blur & 13.1 & 23.1 & 44.3 & 11.3 & 5.3 & 2.0 \\
Zoom blur & 20.0 & 33.0 & 47.6 & 6.7 & 3.0 & 2.0 \\
Contrast & 12.3 & 14.9 & 34.3 & 11.9 & 8.9 & 2.1 \\
Elastic transform & 13.4 & 18.3 & 50.2 & 11.2 & 4.8 & 1.5 \\
Pixelate & 13.1 & 16.8 & 31.4 & 9.5 & 6.6 & 2.7 \\
JPEG compression & 14.4 & 16.6 & 25.2 & 8.8 & 7.6 & 4.4 \\
Frost & 14.2 & 24.9 & 29.5 & 9.2 & 4.4 & 3.5 \\
Snow & 15.1 & 22.8 & 37.1 & 6.9 & 4.1 & 2.5 \\
Fog & 13.4 & 16.2 & 24.3 & 10.4 & 7.0 & 3.4 \\
Brightness & 11.1 & 12.0 & 15.2 & 14.3 & 12.3 & 9.7 \\
Gaussian noise & 13.7 & 20.2 & 45.0 & 10.9 & 5.6 & 1.8 \\
Shot noise & 13.7 & 21.0 & 47.2 & 10.0 & 5.1 & 1.8 \\
Impulse noise & 13.3 & 19.0 & 46.2 & 10.1 & 5.6 & 1.8 \\
\bottomrule
\end{tabular}
\end{table}
\FloatBarrier

\section{Bottom-\texorpdfstring{$K$}{K} Sweep}
\label{app:ksweep}
\begin{table}[!htbp]
\centering
\caption{Number of classes in the universal bottom-$K$ set (seven-model suite): clean matched baseline, and mean (min--max) over the 15 corruptions per severity, with stable tie-breaking. The last row gives the severity-5 mean under independent random tie-breaking per model.}
\label{tab:ksweep}
\small
\begin{tabular}{lcccc}
\toprule
 & $K=10$ & $K=25$ & $K=50$ & $K=100$ \\
\midrule
Clean & 3 & 5 & 11 & 29 \\
Severity 1 & 1.5 (0--4) & 4.0 (0--8) & 9.5 (4--15) & 28.7 (15--36) \\
Severity 3 & 0.9 (0--3) & 2.6 (0--7) & 5.5 (1--12) & 17.9 (4--30) \\
Severity 5 & 0.3 (0--1) & 2.1 (0--7) & 5.2 (1--16) & 9.8 (2--26) \\
Severity 5, random ties & 0.06 & 0.38 & 1.11 & 4.36 \\
\bottomrule
\end{tabular}
\end{table}
\FloatBarrier

\section{Calibration and Selective Prediction}

\label{app:calibration}
\begin{table}[!htbp]
\centering
\caption{Clean-ImageNet accuracy, calibration (ECE, 15 equal-width bins, \%) and AURC (raw risk fraction, lower is better) for all twelve models.}
\label{tab:calibration}
\small
\begin{tabular}{lccc}
\toprule
Model & Acc.\ (\%) & ECE & AURC \\
\midrule
ResNet-50 V1 & 76.15 & 3.69 & 0.0697 \\
ResNet-50 V2 & 80.85 & 41.17 & 0.0749 \\
ResNet-101 & 77.37 & 4.92 & 0.0639 \\
ConvNeXt-T & 82.13 & 15.92 & 0.0611 \\
ConvNeXt-S & 83.64 & 17.60 & 0.0591 \\
EfficientNet-B0 & 77.66 & 6.79 & 0.0690 \\
EfficientNet-B4 & 83.44 & 29.48 & 0.0596 \\
ViT-B/16 & 81.07 & 5.59 & 0.0589 \\
ViT-L/16 & 79.66 & 5.12 & 0.0629 \\
Swin-T & 81.19 & 7.17 & 0.0563 \\
MaxViT-T & 83.43 & 6.57 & 0.0484 \\
ViT-B/16 SWAG & 81.94 & 1.72 & 0.0456 \\
\bottomrule
\end{tabular}
\end{table}
\paragraph{Preprocessing.} All clean evaluations use torchvision's resize and crop sizes with bilinear interpolation (Resize 256 for ConvNeXt-T). Accuracies match torchvision's reported values within $0.07$ points for nine models and are lower by $0.39$ (ConvNeXt-T), $0.28$ (Swin-T) and $0.27$ (MaxViT-T) points for the other three, consistent with the interpolation and resize differences. Section~\ref{sec:swag} uses bicubic interpolation for the SWAG-preprocessed variant.
\FloatBarrier

\section{Natural Distribution Shifts: Per-Model Accuracy}
\label{app:natural}
\begin{figure}[!htbp]
\centering
\includegraphics[width=\linewidth]{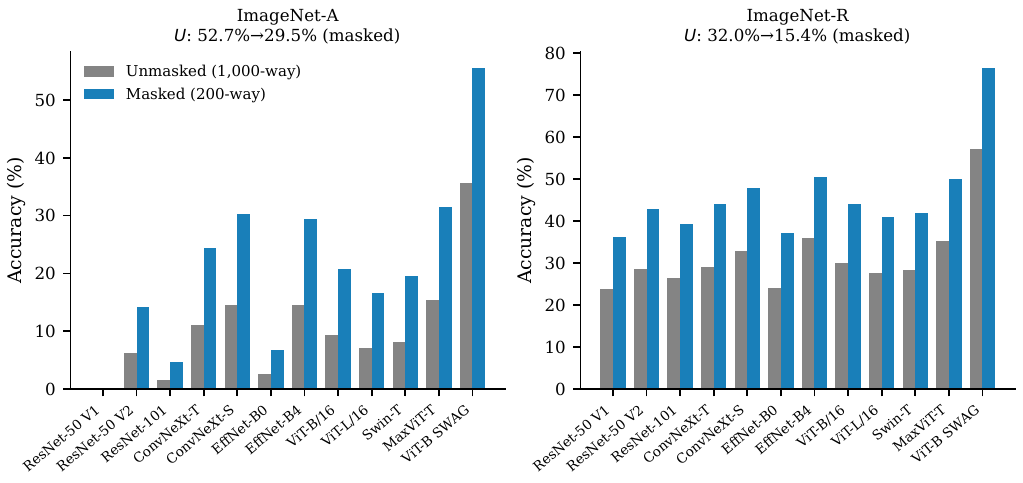}
\caption{Accuracy of the twelve models on ImageNet-A and ImageNet-R, unmasked 1000-way versus 200-class masked protocol. Universal-failure rate: A $52.7\%\to29.5\%$, R $32.0\%\to15.4\%$.}
\label{fig:ood}
\end{figure}

Figure~\ref{fig:ood} shows the top-1 accuracy of the twelve models on ImageNet-A and ImageNet-R under the unmasked 1000-way protocol and under the 200-class protocol, in which logits are restricted to the 200 classes of each benchmark. Restricting the label space raises every model's accuracy. ResNet-50 V1 stays near zero on ImageNet-A ($0.03\%$ masked), consistent with the adversarial filtering of that benchmark against ResNet-50 \citep{hendrycks2021natural}. SWAG is the most accurate model on both benchmarks ($55.5\%$ on A and $76.4\%$ on R, masked).

\FloatBarrier

\end{document}

%% file: math_commands.tex
\usepackage{amsmath,amsfonts,bm}

\def\eqref#1{equation~\ref{#1}}
\def\1{\bm{1}}

\DeclareMathAlphabet{\mathsfit}{\encodingdefault}{\sfdefault}{m}{sl}
\SetMathAlphabet{\mathsfit}{bold}{\encodingdefault}{\sfdefault}{bx}{n}